\documentclass[preprint,12pt,nopreprintline]{elsarticle}

\usepackage{amsmath,amssymb}
\usepackage{graphicx}
\usepackage{booktabs}
\usepackage{placeins}
\usepackage{flafter}
\usepackage{float}
\usepackage[hidelinks]{hyperref}

\begin{document}
\begin{frontmatter}

\title{Response-Guided Content Takeover for Multimodal Object Tracking under Abrupt Illumination Degradation}

\author[aff1]{Yanze Wang}
\author[aff1]{Jinxu Huo}
\author[aff1]{Jie Li}
\author[aff1]{Mandong Hu\corref{cor1}}
\ead{mandonghu@126.com}
\cortext[cor1]{Corresponding author}
\affiliation[aff1]{organization={Qingdao University},
                   addressline={No.~308 Ningxia Road, Shinan District},
                   city={Qingdao},
                   postcode={266071},
                   country={China}}

\begin{abstract}
We propose response-guided content takeover to sustain multimodal object tracking when RGB input abruptly fails. The method dynamically shifts template and search content toward depth and thermal observations and stabilizes this transition through temporal gating, with pretrained tracker parameters frozen. Across 100 RGBDT500 sequences under 12 controlled conditions, event-window intersection over union (IoU) reaches 0.512 under blackout and 0.514 under severe overexposure. These scores exceed the highest baseline scores by 0.110 and 0.091, respectively. On DepthTrack, overall F-score increases from 0.5180 to 0.5312 relative to the same-backbone baseline, with a paired 95\% confidence interval above zero. F-score on the dark-scene attribute increases by 9.52 percentage points. RGBT234 and LasHeR show small observed AUC gains, with paired intervals spanning zero. These results establish a tracking benefit under severe controlled exposure degradation and a positive effect on natural DepthTrack sequences. Code for the trimodal controlled experiments is publicly available at \url{https://github.com/wangyanze123456/rdtnew}.
\end{abstract}


\end{frontmatter}

\section{Introduction}

Visual object tracking estimates an object's location in successive video frames from its initial bounding box. Exposure changes, localized glare, and sudden darkening can alter target appearance within a few frames and disrupt matching. Once localization drift places the target outside the search region, restored illumination may be insufficient to recover tracking. Tracking through abrupt illumination changes therefore requires timely adjustment of the content used for matching.

Single-object tracking has advanced through Siamese matching, overlap prediction, online discriminative modeling, probabilistic regression, and unified Transformer architectures\cite{ref1,ref2,ref3,ref4,ref5,ref6,ref7,ref8}. These developments improve target representation and localization. Under abrupt darkening or saturation, the tracker must also determine which sensor content can sustain matching as RGB appearance degrades.

Depth and thermal observations complement RGB appearance. RGB-D tracking uses spatial and geometric cues\cite{ref9}, whereas RGB-T tracking uses thermal radiation to support localization under poor illumination\cite{ref10,ref11}. Multimodal information can be combined at the input, feature, or decision level, with outcomes shaped by the representation and quality of each modality\cite{ref12}. RGBDT500 provides synchronized RGB, depth, and thermal observations. Its RDTTrack baseline introduces auxiliary information into a pretrained tracking backbone through visual prompts\cite{ref13}. The content supplied to this matching pathway determines how auxiliary observations support tracking during RGB failure.

The use of auxiliary cues leaves a control problem when RGB input abruptly fails: determining when matching content should shift, how much RGB content should be replaced, and how to prevent repeated switching. In a frozen tracker such as RDTTrack, these decisions govern whether available depth and thermal observations can sustain template--search matching as RGB appearance degrades.

We address this problem through response-guided content takeover. Exposure and tracking responses determine takeover demand, auxiliary responses allocate depth and thermal contributions, and temporal constraints regulate entry, persistence, and exit. The same coefficients adjust template and search content jointly. This mechanism redirects matching toward informative observations while reusing the pretrained tracker.

Controlled experiments examine whether takeover maintains localization during abrupt exposure events and after illumination recovers. They show gains under blackout and severe overexposure, extending into the recovery segment. Evaluation on natural sequences further shows improved tracking on DepthTrack and modest AUC gains on RGBT234 and LasHeR. Our contributions are summarized as follows.

\begin{enumerate}
\item We introduce content takeover during inference with frozen tracker parameters. The mechanism jointly mixes template and search features after patch embedding and controls RGB replacement strength separately from auxiliary contributions.

\item We develop temporal gating that combines exposure statistics with tracking responses. The gate updates takeover strength at each frame and regulates state transitions through a minimum dwell period and asymmetric exit constraints.

\item Controlled experiments on 100 RGBDT500 sequences demonstrate localization gains under blackout and severe overexposure, together with higher recovery-window IoU than RDTTrack. Paired evaluation on natural sequences establishes a positive effect on DepthTrack and shows smaller observed gains on the RGB-T datasets.
\end{enumerate}

\section{Related Work}

\subsection{Multimodal Tracking and Content Fusion}

One-stream Transformer trackers jointly model template and search features. OSTrack provides a pretrained backbone widely used in multimodal tracking\cite{ref14}. Visual prompting and low-rank adaptation transfer pretrained representations by freezing most backbone parameters and learning a small set of additional parameters\cite{ref15,ref16}. These techniques support adaptation when multimodal training data are limited.

MFGNet regulates feature contributions through modality-aware filter generation\cite{ref17}. ViPT adapts a frozen pretrained tracker using visual prompts\cite{ref18}, while SDSTrack learns multimodal representations through symmetric adapters and self-distillation\cite{ref19}. DreamTrack models temporal dynamics and predicts multiple possible future target trajectories\cite{ref20}. For RGB-T tracking, MPANet combines scale-aware attention, prompt interaction, and fusion adapters\cite{ref21}. These methods improve representation learning, temporal modeling, and cross-modal interaction. Our method uses input degradation and tracking responses to adjust matching content in a frozen tracker.

RGBDT500 extends multimodal tracking to synchronized RGB, depth, and thermal inputs and introduces the RDTTrack baseline\cite{ref13}. Within this framework, we adjust the source of template and search content under severe RGB degradation. Auxiliary allocation and temporal state constraints jointly govern this adjustment.

\subsection{Reliability Estimation and Temporal Gating}

Modality reliability is commonly estimated from input features, template reconstruction errors, or tracking responses. Existing methods weight modality contributions using reconstruction errors from nonnegative multimodal templates\cite{ref22}, correlation-filter responses, or peak-to-sidelobe ratios\cite{ref23,ref24}. Other methods estimate feature reliability at the modality, channel, and spatial levels\cite{ref25,ref26}. Response-adaptive fusion and dynamic recovery select the dominant source of information as modality quality changes\cite{ref27}. Average peak-to-correlation energy (APCE) measures the concentration of a response map\cite{ref28}. The distinction between classification and state estimation further motivates combining input and response cues\cite{ref29}.

Tracking-failure detection and recovery methods detect drift and reacquire targets through reliability verification, parallel correlation responses, or long-term redetection\cite{ref30,ref31,ref32}. Our method adjusts matching content during local search, using synchronized auxiliary observations to respond to abrupt RGB degradation.

Low-light enhancement methods recover dark images from raw sensor data or adjust brightness and contrast without paired supervision\cite{ref33,ref34}. Our gate computes exposure statistics from the original RGB search patch and uses them to regulate depth and thermal contributions.

Our method uses input and response statistics for distinct decisions. Exposure statistics characterize RGB degradation, and the previous tracking response confirms takeover demand. Current auxiliary responses determine depth and thermal contributions. During active takeover, an extreme-exposure condition constrains the maintained strength when nearly uniform inputs produce spuriously confident responses.

Temporal gating regulates repeated state transitions. Dwell-time mechanisms limit switching frequency to suppress chattering in hybrid systems\cite{ref35,ref36,ref37}. We incorporate a minimum hold time and a separate exit condition into content takeover and evaluate the resulting gate trajectories and localization performance.

\subsection{Inference-Time Content Takeover}

The takeover module operates after patch embedding and before the prompt branches. With model parameters frozen, it jointly mixes template and search features and controls takeover strength separately from auxiliary allocation. The trimodal implementation uses current auxiliary responses to assign depth and thermal contributions. The bimodal implementation retains the available auxiliary branch. We compare each implementation with the corresponding tracker with takeover disabled.

\section{Proposed Method}

\subsection{Problem Formulation and Overall Framework}

\begin{figure}[t]
\centering
\includegraphics[width=\linewidth,keepaspectratio]{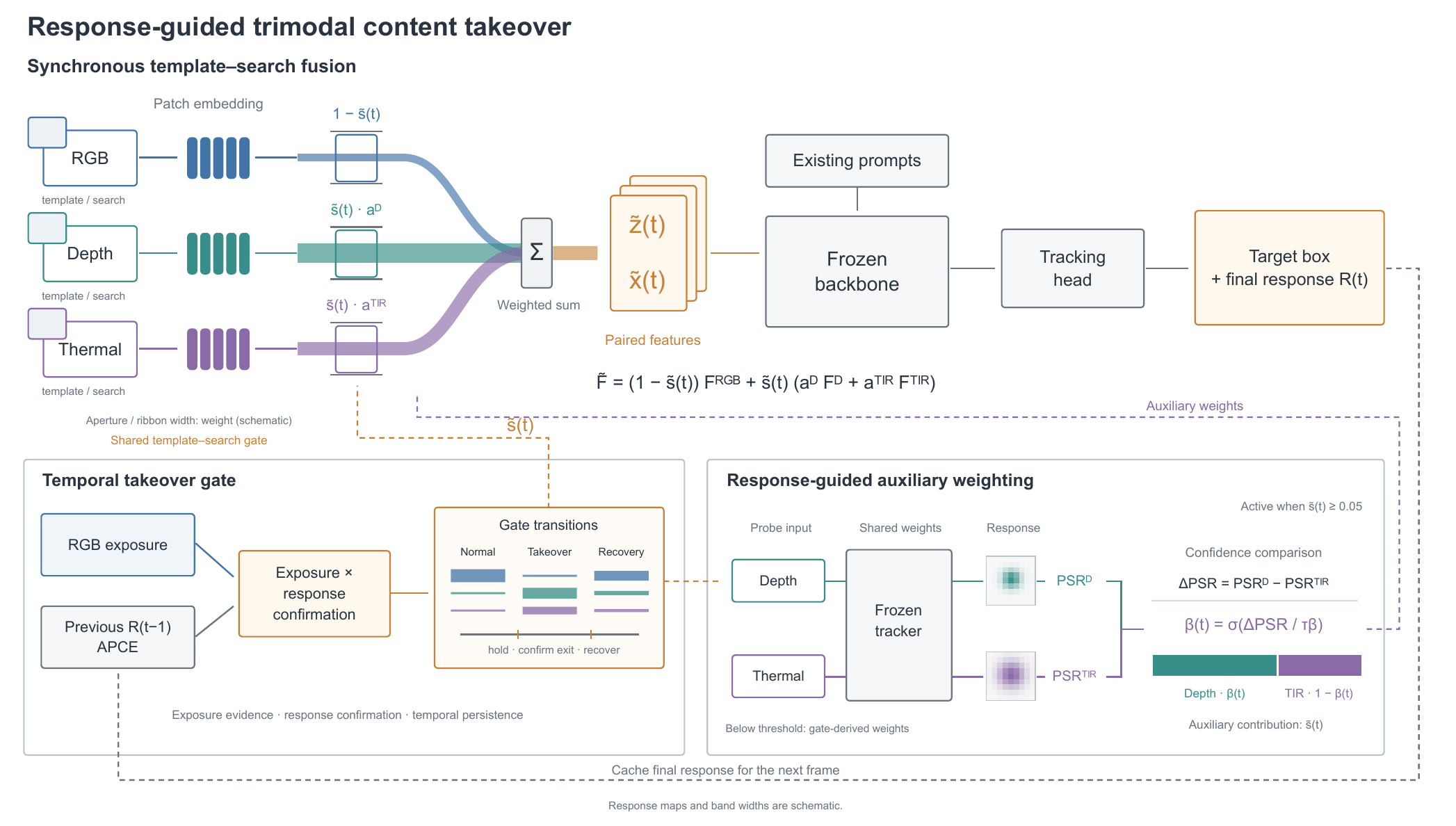}
\caption{Overview of trimodal content takeover. The first stage estimates takeover strength and regulates state transitions. The second stage allocates depth and thermal contributions from auxiliary responses. The same coefficients mix template and search features.}\label{fig:1}
\end{figure}

Given an initial bounding box and synchronized RGB, depth, and thermal sequences, the tracker predicts the target location from template and search representations. We freeze the RDTTrack backbone, prompt branches, and prediction head, and apply content gating after patch embedding. As shown in Fig.~\ref{fig:1}, the method estimates takeover strength, applies temporal constraints, and probes auxiliary responses when required. It then mixes template and search features using the same coefficients. Section~\ref{sec:bimodal} describes the implementation for bimodal datasets.

At frame $t$, let $\tilde{s}_t\in[0,1]$ denote takeover strength after temporal constraints. Let $a_{\mathrm D,t}$ and $a_{\mathrm{TIR},t}$ denote the depth and thermal mixing coefficients, respectively. The three content weights are defined as
\begin{equation}\label{eq:weights}
\alpha_{\mathrm{RGB},t}=1-\tilde{s}_t,\qquad
\alpha_{\mathrm D,t}=\tilde{s}_t a_{\mathrm D,t},\qquad
\alpha_{\mathrm{TIR},t}=\tilde{s}_t a_{\mathrm{TIR},t}.
\end{equation}
The strength $\tilde{s}_t$ controls RGB attenuation, and the auxiliary coefficients determine depth and thermal contributions. The gate updates takeover strength at each frame. When probing is active, the coefficients are $\beta_t$ and $1-\beta_t$, where $\beta_t\in[0,1]$ is estimated from current auxiliary responses. Otherwise, the gate computes each coefficient using a stabilized denominator, as specified in Section~\ref{sec:auxiliary}. Content weights sum to one in the probing branch. In the fallback branch, their sum follows the stabilized normalization in Eq.~\eqref{eq:psr}.

\subsection{Visible-Light Degradation and Takeover Strength Estimation}\label{sec:exposure}

The first-stage gate combines exposure statistics with tracking responses. It computes exposure statistics from the cropped and resized RGB search patch for the current frame. Pixel values are converted to floating point and divided by 255, yielding $X\in[0,1]^{H\times W\times3}$. These statistics are computed before mean subtraction or division by the channel standard deviations. The network input undergoes those standardization steps separately. We measure saturation as the fraction of pixels exceeding the saturation threshold and brightness as the unweighted mean across RGB channels and spatial positions:
\begin{equation}\label{eq:exposure}
\begin{aligned}
\operatorname{sat}(X)&=\frac{1}{HW}\sum_p \mathbf{1}\!\left[\max_c X_c(p)>\theta_s\right],\\
\ell(X)&=\frac{1}{3HW}\sum_c\sum_p X_c(p).
\end{aligned}
\end{equation}
Here, $H$ and $W$ denote the search-patch dimensions, $p$ indexes pixels, and $c$ indexes RGB channels. A pixel is saturated when any channel exceeds $\theta_s=0.98$. The brightness $\ell(X)$ is the unweighted mean of all RGB values. We define the RGB usability score as
\begin{equation}\label{eq:rgb-score}
q_{\mathrm{RGB}}=a\ell(X)+b-g_s\operatorname{sat}(X),
\end{equation}
where $a$ scales the brightness term, $b$ sets the score offset, and $g_s$ controls the saturation penalty. The brightness and saturation terms capture darkening and overexposure, respectively.

We normalize the score vector $\mathbf q=(q_{\mathrm{RGB}},0,0)$ using a softmax with prior bias $\mathbf b_0$. This gives the exposure weights $\mathbf w$ and initial takeover strength:
\begin{equation}\label{eq:softmax}
\mathbf w=\operatorname{softmax}\!\left(\frac{\mathbf q}{\tau}+\mathbf b_0\right),\qquad
s_{\mathrm{exp}}=1-w_{\mathrm{RGB}}.
\end{equation}
In the main configuration, the depth and thermal scores are zero. Current auxiliary responses determine their allocation when probing is active, as described in Section~\ref{sec:auxiliary}. The temperature $\tau$ controls softmax normalization, and $\mathbf b_0$ specifies the modality prior under normal input.

The gate uses historical tracking quality to confirm the takeover demand indicated by exposure statistics. At frame $t$, it computes the average peak-to-correlation energy (APCE) of the previous final response map $R_{t-1}$:
\begin{equation}\label{eq:apce}
\operatorname{APCE}(R)=
\frac{(\max R-\min R)^2}
{\max\!\left(\frac{1}{N_\Omega}\sum_{p\in\Omega}(R_p-\min R)^2,\varepsilon\right)}.
\end{equation}
Here, $\Omega$ denotes the set of response-map pixels, $N_\Omega$ is the number of pixels, and $\varepsilon=10^{-6}$ provides numerical stability. Let $A_{t-1}=\operatorname{APCE}(R_{t-1})$ and let $B_t$ denote the healthy reference used at frame $t$. The confirmation score and reference update are defined as
\begin{equation}\label{eq:confirmation}
\begin{aligned}
c_t&=\operatorname{clip}\!\left(\frac{1-A_{t-1}/(B_t+\varepsilon)}{\delta},0,1\right),\\
B_{t+1}&=
\begin{cases}
\lambda B_t+(1-\lambda)A_{t-1},&c_t<0.5,\\
B_t,&c_t\geq 0.5,
\end{cases}
\end{aligned}
\end{equation}
where $\delta=0.5$ and $\lambda=0.98$. The APCE of the first available response initializes the healthy reference. At the first frame, the gate uses exposure strength alone because no historical response is available. After each prediction, it stores the final response for use at the next frame. The reference is updated only when $c_t<0.5$, limiting the influence of degraded responses on the reference. Before temporal constraints are applied, takeover strength is computed as
\begin{equation}\label{eq:takeover-pre}
s_t=s_{\mathrm{exp},t}\left[1-g_c(1-c_t)\right],
\end{equation}
where $g_c$ controls response confirmation and is set to $g_c=1$ in the main configuration. The temporal rules in Section~\ref{sec:temporal} transform $s_t$ into $\tilde{s}_t$.

\subsection{Response-Guided Allocation of Auxiliary Modalities}\label{sec:auxiliary}

When $\tilde{s}_t\geq0.05$, separate forward passes with depth-only and thermal-only content produce the current response maps $R_{\mathrm D,t}$ and $R_{\mathrm{TIR},t}$. We score each response by normalizing the peak's deviation from the whole-map mean using the whole-map standard deviation:
\begin{equation}\label{eq:psr}
\begin{aligned}
\operatorname{PSR}_{m,t}&=\frac{\max R_{m,t}-\operatorname{mean}(R_{m,t})}
{\operatorname{std}(R_{m,t})+\varepsilon},\quad m\in\{\mathrm D,\mathrm{TIR}\},\\
\beta_t&=\sigma\!\left(\frac{\operatorname{PSR}_{\mathrm D,t}-\operatorname{PSR}_{\mathrm{TIR},t}}{\tau_\beta}\right),\\
d_t&=w_{\mathrm D,t}+w_{\mathrm{TIR},t}+\varepsilon_a,\\
(a_{\mathrm D,t},a_{\mathrm{TIR},t})&=
\begin{cases}
(\beta_t,1-\beta_t),&\tilde{s}_t\geq0.05,\\
(w_{\mathrm D,t}/d_t,w_{\mathrm{TIR},t}/d_t),&\tilde{s}_t<0.05.
\end{cases}
\end{aligned}
\end{equation}
The response statistic includes every pixel in the map, including the peak neighborhood; $\sigma$ denotes the logistic sigmoid. We set $\tau_\beta=0.5$ and $\varepsilon_a=10^{-9}$ in the main configuration. The probing decision uses the final strength after the state update. For single-sample tracking with $\tilde{s}_t<0.05$, the method skips probing and retains the gate coefficients defined in Eq.~\eqref{eq:psr}. This fallback applies when the fixed-ratio and image-statistics allocation options are disabled. The coefficients enter content mixing directly, with no additional normalization. Equal auxiliary scores and priors produce equal coefficients in the main configuration. Each coefficient approaches 0.5 when $w_{\mathrm D,t}+w_{\mathrm{TIR},t}\gg\varepsilon_a$. Their sum is $(w_{\mathrm D,t}+w_{\mathrm{TIR},t})/d_t$, which can be substantially below one for small raw auxiliary weights. In the probing branch, the sigmoid maps the response-score difference to a continuous auxiliary allocation.

\subsection{Temporal Switching Constraints}\label{sec:temporal}

Takeover changes the response used by the gate at the next frame. We regulate the resulting feedback through an entry threshold $\theta_{\mathrm{on}}$, an exit threshold $\theta_{\mathrm{off}}$, and a dwell period $N$. Let $E_t$, $h_t$, and $m_t$ denote the takeover state, remaining dwell count, and consecutive low-strength count, respectively. At the first state-machine call of each sequence, all states are initialized to $E_0=h_0=m_0=0$. Each frame first evaluates $s_t\geq\theta_{\mathrm{on}}$ using the strength before temporal constraints. It then updates $m_t$ and determines $E_t$ using the previous dwell count:
\begin{equation}\label{eq:entry}
\begin{aligned}
m_t&=\begin{cases}
m_{t-1}+1,&s_t\leq\theta_{\mathrm{off}},\\
0,&s_t>\theta_{\mathrm{off}},
\end{cases}\\
E_t&=\begin{cases}
1,&s_t\geq\theta_{\mathrm{on}},\\
0,&h_{t-1}\leq0\ \land\ m_t\geq M,\\
E_{t-1},&\text{otherwise}.
\end{cases}
\end{aligned}
\end{equation}
After determining the new state, the gate updates the dwell counter as
\begin{equation}\label{eq:exit}
h_t=\begin{cases}
N,&s_t\geq\theta_{\mathrm{on}},\\
\max(h_{t-1}-1,0),&s_t<\theta_{\mathrm{on}}.
\end{cases}
\end{equation}
Every frame that meets the entry threshold resets the dwell counter to $N$, including frames in which takeover is already active. Exit requires both $h_{t-1}\leq0$ and the updated low-strength count $m_t\geq M$. A frame starting with a dwell count of one therefore remains in takeover before the counter is reduced to zero. Since the counter is nonnegative, $h_{t-1}\leq0$ is equivalent to $h_{t-1}=0$. The gap between the entry and exit thresholds provides hysteresis, while the dwell period enforces temporal persistence.

The updated state then determines the final strength. Let $K_t$ denote extreme exposure, defined by $\operatorname{sat}(X_t)\geq\theta_{\mathrm{cat}}$ or $\ell(X_t)\leq\theta_\ell$. The final strength is
\begin{equation}\label{eq:catastrophic}
\tilde{s}_t=\begin{cases}
s_t,&E_t=0,\\
\max(s_{\mathrm{exp},t},\theta_{\mathrm{on}}),&E_t=1\ \land\ K_t,\\
\max(s_t,\theta_{\mathrm{on}}),&E_t=1\ \land\ \neg K_t,
\end{cases}
\end{equation}
where $\theta_{\mathrm{cat}}=0.90$ and $\theta_\ell=0.02$. The dark-input condition uses the unweighted RGB mean in Eq.~\eqref{eq:exposure}. Inactive takeover retains the strength before temporal constraints. During active takeover, extreme exposure imposes a lower bound based on the exposure branch.

\subsection{Template Synchronization and Implementation}

We mix content after patch embedding and before the prompt branches. Template and search representations share the same $\tilde{s}_t$, $a_{\mathrm D,t}$, and $a_{\mathrm{TIR},t}$:
\begin{equation}\label{eq:mix}
\begin{aligned}
z_{\mathrm{mix},t}&=(1-\tilde{s}_t)z_{\mathrm{RGB}}+\tilde{s}_t[a_{\mathrm D,t}z_{\mathrm D}+a_{\mathrm{TIR},t}z_{\mathrm{TIR}}],\\
x_{\mathrm{mix},t}&=(1-\tilde{s}_t)x_{\mathrm{RGB}}+\tilde{s}_t[a_{\mathrm D,t}x_{\mathrm D}+a_{\mathrm{TIR},t}x_{\mathrm{TIR}}].
\end{aligned}
\end{equation}
Here, $z_m$ and $x_m$ denote the template and search features of modality $m$, respectively. Synchronous mixing maintains the same modality composition on both sides of the match. The mixed features pass through the frozen prompt branches, backbone, and prediction head. At each frame, the gate reads historical APCE, computes takeover strength, and applies the temporal rules. The tracker then probes auxiliary responses when required, predicts from the mixed features, and caches the final response. A probing frame requires one additional forward pass for depth and one for thermal content.

\subsection{Adaptation to Real Bimodal Datasets}\label{sec:bimodal}

RGBT234 and LasHeR provide RGB and thermal observations, whereas DepthTrack provides RGB and depth. For bimodal adaptation, we remove the unavailable auxiliary branch and the orthogonalization between the two auxiliary modalities. In the existing auxiliary convolution and fusion layers, we retain the weight columns corresponding to the available modality. All adaptation experiments use the same pretrained RDTTrack weights and perform inference directly on the target datasets.

RGB-T adaptation fixes the depth share at $\beta=0$, and RGB-D adaptation fixes it at $\beta=1$. The corresponding auxiliary coefficients are $(0,1)$ and $(1,0)$, respectively. Both implementations omit the two-branch response probes. The exposure-response gate in Section~\ref{sec:exposure} and temporal rules in Section~\ref{sec:temporal} update takeover strength at every frame. The resulting coefficients apply synchronously to template and search features. The same-backbone baseline uses the identical projected architecture and pretrained weights with takeover disabled. The proposed method enables content mixing and the associated response-state updates.

\section{Experiments}

\subsection{Controlled Degradation Settings and Baselines}

We evaluate content takeover under controlled exposure degradation and on natural tracking sequences. The controlled experiments use the first 100 frames of sequences 001--100 in the RGBDT500 test set. The three modalities are synchronized in time. Depth uses the official pseudocolor representation, and thermal images are grayscale. We inject degradation into frames 40--70. Frames 1--39, 40--70, and 71--100 define the normal, event, and recovery segments, respectively. We report the area under the success curve (AUC) for each complete sequence and mean intersection over union (IoU) within each segment. All methods run in the same cloud CUDA environment and use identical frame alignment and bounding-box conventions.

Table~\ref{tab:1} lists the normal condition and 11 controlled degradation conditions. RGB darkening scales pixel values by a gain factor, while overexposure increases the gain and clips the resulting values. Blackout sets RGB values to zero. Thermal degradation compresses contrast, and depth degradation randomly zeros pixels in the pseudocolor representation. These operations apply only within the event window; the remaining frames retain their original inputs.

\begin{table}[tbp]
\centering
\scriptsize
\setlength{\tabcolsep}{3pt}
\resizebox{\linewidth}{!}{%
\begin{tabular}{@{}lll@{}}
\toprule
\textbf{Condition} & \textbf{Setting} & \textbf{Degradation operation} \\
\midrule
S0 Normal & All three modalities normal & None \\
S1-a Mild darkening & RGB gain 0.3 & Multiplicative RGB scaling \\
S1-b Moderate darkening & RGB gain 0.15 & As above \\
S1-c Blackout & RGB set to zero & As above, gain 0 \\
S2a-a Mild overexposure & RGB gain 2 & RGB amplification and clipping \\
S2a-b Moderate overexposure & RGB gain 4 & As above \\
S2a-c Severe overexposure & RGB gain 8 & As above \\
S2b Localized glare & Smooth elliptical glare & Add local bright patch to RGB \\
S3a Low thermal contrast & Thermal contrast compression & Thermal contrast scaled to 20\% \\
S4 Overexposure + thermal & Moderate overexposure + thermal degradation & Combine two degradations \\
S5 Depth holes & 30\% depth holes & Randomly zero depth representation \\
S6 Three-way degradation & Overexposure + thermal + depth & Combine three degradations \\
\bottomrule
\end{tabular}
}
\caption{Normal and degraded input conditions used in the controlled experiments}\label{tab:1}
\end{table}

The baselines include trimodal RDTTrack; bimodal SDSTrack-RGBT, SDSTrack-RGBD, ViPT-RGBT, and ViPT-RGBD; and unimodal OSTrack-256. SDSTrack and ViPT use the released weights and official configurations for their respective modalities\cite{ref18,ref19}. They are evaluated without fine-tuning on the test sequences. Each configuration receives its specified modalities and shares the same annotations and degradation window. On natural datasets, our method and the same-backbone baseline use the identical projected architecture and pretrained weights.

An asterisk marks results reused across conditions with identical effective inputs. For RGB-D methods, thermal-only degradation leaves the input unchanged, so the normal-input result is reused. Combined RGB--thermal degradation uses the result for RGB-only degradation at the same severity.

The gate computes takeover strength at every frame. In the trimodal implementation, current auxiliary responses determine $\beta_t$ when probing is active. Otherwise, content mixing uses the two gate coefficients with denominator stabilization $\varepsilon_a=10^{-9}$ and no further normalization. The bimodal implementations fix $\beta$ at 0 or 1 according to the available modality and update takeover strength dynamically. The main configuration uses $\theta_{\mathrm{on}}=0.5$, $\theta_{\mathrm{off}}=0.2$, $N=5$, $M=3$, and $\tau_\beta=0.5$. The exposure parameters are $a=60$, $b=-4$, $g_s=70$, $\theta_s=0.98$, $\tau=0.3$, and $\mathbf b_0=(6,-3,-3)$. Response confirmation uses $\delta=0.5$, $\lambda=0.98$, and $g_c=1$. The extreme-exposure thresholds are $\theta_{\mathrm{cat}}=0.90$ and $\theta_\ell=0.02$. We disable the auxiliary-statistics scoring branch and the exponential moving average of takeover strength. The same hyperparameters are used for the 100-sequence controlled evaluation and all three natural datasets. The ablation and sensitivity experiments change only the stated components or parameters.

\subsection{Natural Datasets and Evaluation Protocol}

We evaluate natural tracking on all 234 RGBT234 sequences\cite{ref11}, 245 LasHeR test sequences\cite{ref10}, and 50 DepthTrack test sequences\cite{ref9}. Each method uses the original observations and the first-frame annotation for initialization, followed by one-pass tracking without ground-truth resets. Our method and the same-backbone baseline use the bimodal architecture described in Section~\ref{sec:bimodal}. Gate parameters remain the same as in the controlled experiments.

For RGB-T evaluation, we use RGB annotations and XYWH bounding boxes. We report success AUC, center-location precision at 20 pixels (P@20), and mean IoU. AUC is computed at 101 thresholds over $[0,1]$. At each threshold, we calculate the fraction of frames with IoU strictly greater than that threshold, then average equally across thresholds and sequences. LasHeR evaluation uses the \texttt{init.txt} annotations aligned with the complete video frames. The same evaluation implementation is applied to every method.

DepthTrack evaluation constructs precision-recall curves by thresholding prediction confidence. We compute a curve for each sequence, average the curves equally across sequences, and report the maximum F-score of the aggregate curve. The initialization prediction is excluded from scoring, while the visible initialization frame remains in the recall denominator. We estimate paired intervals using 10{,}000 bootstrap resamples at the sequence level with seed 20261019. Each resample uses the same sequence indices for both methods. DepthTrack F-score is recomputed from the aggregate curve for every resample. These intervals quantify sequence-sampling uncertainty for the evaluated runs.

\FloatBarrier
\subsection{Tracking under Controlled Degradation}

Tables~\ref{tab:2} and \ref{tab:3} report event-window IoU and full-sequence AUC across illumination severities. Event-window IoU measures localization during degradation. Full-sequence AUC includes the normal, degraded, and recovery segments and measures performance throughout the tracking sequence.

\begin{samepage}
Across the 100 sequences, event-window IoU reaches 0.512 under blackout and 0.514 under severe overexposure (Table~\ref{tab:2}). The corresponding gains over the highest baseline scores are 0.110 and 0.091. Under moderate darkening and moderate overexposure, our method achieves 0.667 and 0.561, respectively, exceeding all compared baselines. Event-window IoU is 0.500 under S4 and 0.453 under S6. The largest gains occur when RGB matching information is severely degraded.
\end{samepage}

\begin{table}[!htbp]
\centering
\scriptsize
\setlength{\tabcolsep}{3pt}
\resizebox{\linewidth}{!}{%
\begin{tabular}{@{}lrrrrrrr@{}}
\toprule
\textbf{Condition} & \textbf{Ours RGBDT} & \textbf{RDTTrack RGBDT} & \textbf{SDSTrack RGBT} & \textbf{SDSTrack RGBD} & \textbf{ViPT RGBT} & \textbf{ViPT RGBD} & \textbf{OSTrack RGB} \\
\midrule
S0 Normal & 0.816 & 0.819 & 0.730 & 0.789 & 0.764 & 0.807 & 0.791 \\
S1-a Mild darkening & 0.763 & 0.767 & 0.685 & 0.711 & 0.681 & 0.746 & 0.755 \\
S1-b Moderate darkening & 0.667 & 0.656 & 0.600 & 0.538 & 0.528 & 0.642 & 0.655 \\
S1-c Blackout & 0.512 & 0.039 & 0.402 & 0.072 & 0.161 & 0.064 & 0.018 \\
S2a-a Mild overexposure & 0.749 & 0.759 & 0.701 & 0.725 & 0.733 & 0.730 & 0.736 \\
S2a-b Moderate overexposure & 0.561 & 0.474 & 0.539 & 0.489 & 0.519 & 0.511 & 0.435 \\
S2a-c Severe overexposure & 0.514 & 0.176 & 0.423 & 0.230 & 0.261 & 0.203 & 0.153 \\
S2b Localized glare & 0.792 & 0.794 & 0.722 & 0.757 & 0.746 & 0.769 & 0.767 \\
S3a Low thermal contrast & 0.821 & 0.824 & 0.750 & 0.789* & 0.767 & 0.807* & 0.791* \\
S4 Overexposure + thermal & 0.500 & 0.478 & 0.488 & 0.489* & 0.467 & 0.511* & 0.435* \\
S5 Depth holes & 0.816 & 0.818 & 0.730* & 0.796 & 0.764* & 0.804 & 0.791* \\
S6 Three-way degradation & 0.453 & 0.467 & 0.488* & 0.470 & 0.467* & 0.475 & 0.435* \\
\bottomrule
\end{tabular}
}
\caption{Mean event-window IoU under controlled input degradation}\label{tab:2}
\end{table}

Under normal input, our method and RDTTrack achieve event-window IoU scores of 0.816 and 0.819, respectively. The scores are 0.763 and 0.767 under mild darkening, and 0.749 and 0.759 under mild overexposure. Our method surpasses RDTTrack under moderate darkening, moderate overexposure, blackout, and severe overexposure. The gains are largest under blackout and severe overexposure.

\begin{figure}[!htbp]
\centering
\includegraphics[width=\linewidth,keepaspectratio]{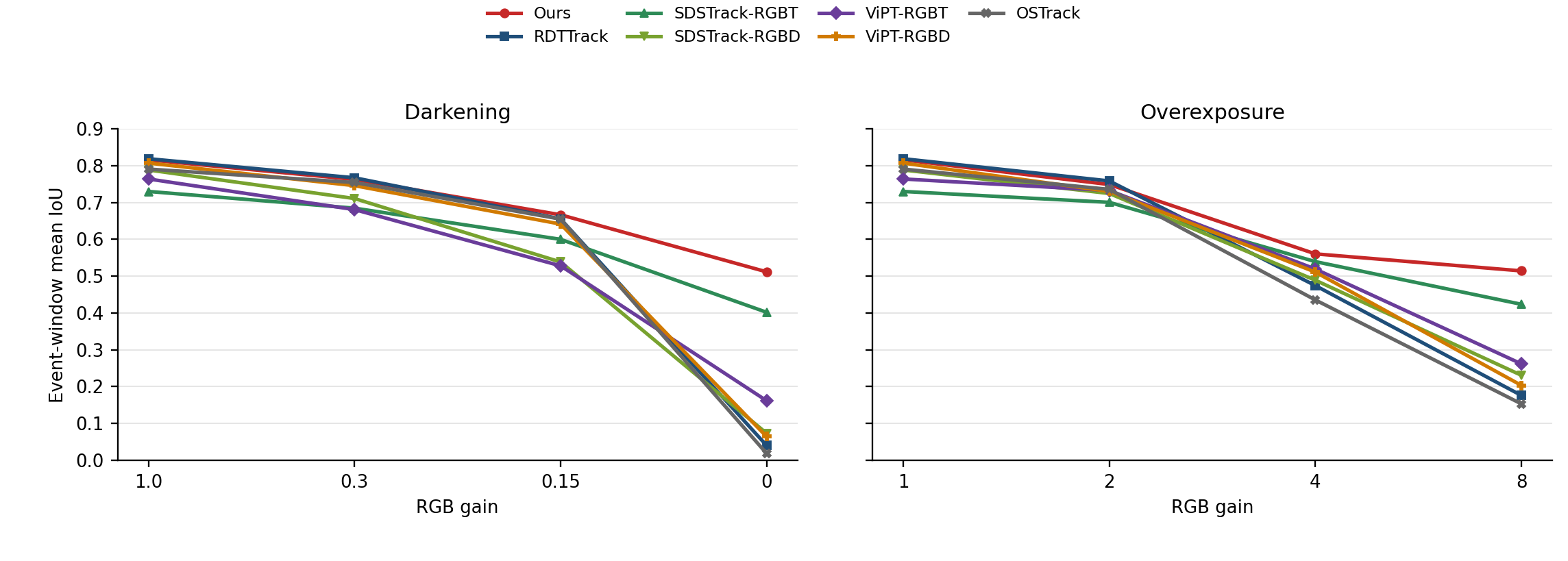}
\caption{Event-window IoU across illumination severities. Left: darkening with decreasing RGB gain. Right: overexposure with increasing gain and clipping. Each point averages sequences 001--100.}\label{fig:2}
\end{figure}

Figure~\ref{fig:2} traces event-window IoU as degradation severity increases across the 100 sequences. The methods achieve relatively high IoU under mild darkening and overexposure. As RGB gain decreases or overexposure intensifies, our method separates from the baselines and achieves the highest IoU at the most severe settings. The takeover benefit is greatest when RGB matching information is severely degraded.

Full-sequence AUC reaches 0.714 under both blackout and severe overexposure, exceeding the highest baseline score by 0.080 in each condition (Table~\ref{tab:3}). Under mild darkening and mild overexposure, AUC is 0.787 and 0.785, respectively, compared with 0.806 under normal input. The full-sequence results capture both event-window gains and the subsequent recovery.

\begin{table}[!htbp]
\centering
\scriptsize
\setlength{\tabcolsep}{3pt}
\resizebox{\linewidth}{!}{%
\begin{tabular}{@{}lrrrrrrr@{}}
\toprule
\textbf{Condition} & \textbf{Ours RGBDT} & \textbf{RDTTrack RGBDT} & \textbf{SDSTrack RGBT} & \textbf{SDSTrack RGBD} & \textbf{ViPT RGBT} & \textbf{ViPT RGBD} & \textbf{OSTrack RGB} \\
\midrule
S0 Normal & 0.806 & 0.807 & 0.741 & 0.790 & 0.769 & 0.806 & 0.797 \\
S1-a Mild darkening & 0.787 & 0.788 & 0.733 & 0.757 & 0.731 & 0.781 & 0.782 \\
S1-b Moderate darkening & 0.763 & 0.755 & 0.700 & 0.692 & 0.682 & 0.747 & 0.745 \\
S1-c Blackout & 0.714 & 0.503 & 0.634 & 0.501 & 0.549 & 0.528 & 0.483 \\
S2a-a Mild overexposure & 0.785 & 0.789 & 0.735 & 0.770 & 0.757 & 0.775 & 0.775 \\
S2a-b Moderate overexposure & 0.731 & 0.688 & 0.683 & 0.674 & 0.678 & 0.686 & 0.662 \\
S2a-c Severe overexposure & 0.714 & 0.575 & 0.634 & 0.569 & 0.586 & 0.574 & 0.555 \\
\bottomrule
\end{tabular}
}
\caption{Full-sequence AUC across darkening and overexposure severities}\label{tab:3}
\end{table}

\begin{figure}[!htbp]
\centering
\includegraphics[width=\linewidth,keepaspectratio]{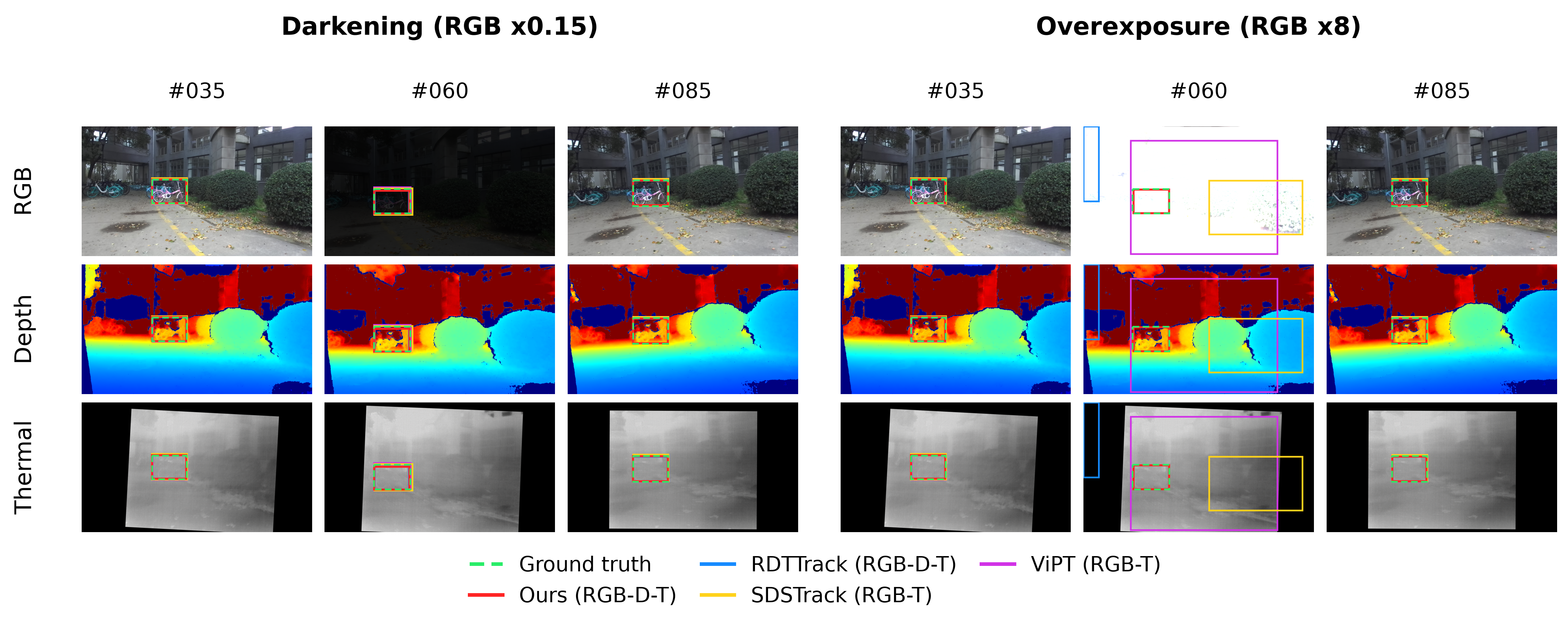}
\caption{Tracking results on sequence 002 under darkening and overexposure. Left: RGB gain 0.15 during frames 40--70. Right: RGB gain 8 with clipping during the same window. Each half shows RGB, depth, and thermal images at frames 35, 60, and 85. Green dashed boxes denote ground truth. Red, blue, yellow, and purple solid boxes denote predictions from our method, RDTTrack, SDSTrack-RGBT, and ViPT-RGBT, respectively. Depth and thermal inputs retain their original values.}\label{fig:3}
\end{figure}

\begin{figure}[!htbp]
\centering
\includegraphics[width=\linewidth,keepaspectratio]{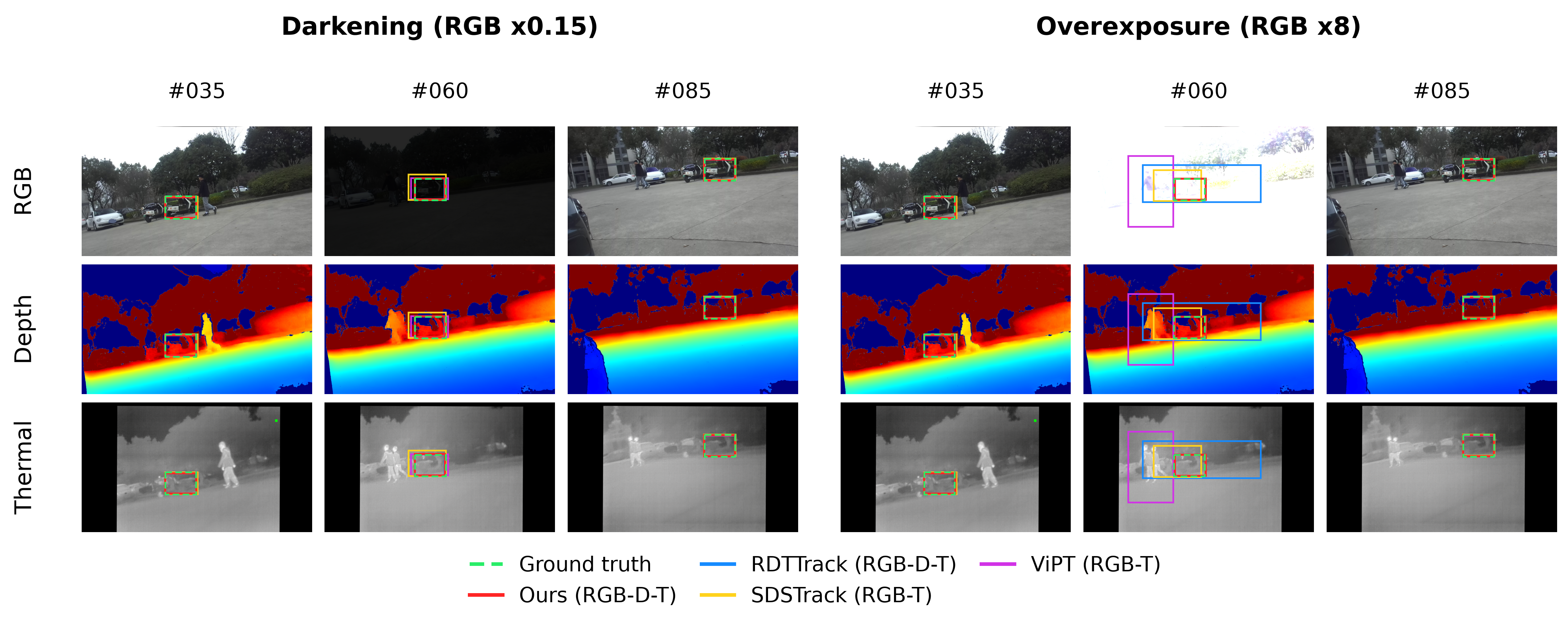}
\caption{Tracking results on sequence 004 under darkening and overexposure. The layout, degradation levels, frame indices, and method colors follow Fig.~\ref{fig:3}. Each method's predicted boxes are overlaid on aligned RGB, depth, and thermal images. The legend identifies the input modalities.}\label{fig:4}
\end{figure}

Figures~\ref{fig:3} and \ref{fig:4} show RGBDT500 sequences 002 and 004 under controlled degradation. Each figure displays moderate darkening on the left and severe overexposure on the right. Both halves show RGB, depth, and thermal images at frames 35, 60, and 85, corresponding to the normal, event, and recovery segments. The bounding boxes come from the frame-wise outputs used in Table~\ref{tab:2} and are overlaid on aligned multimodal frames. Depth visualization uses the same clipping, normalization, and JET pseudocolor mapping as the experiments.

Under moderate darkening, our method achieves frame-60 IoU scores of 0.872 on sequence 002 and 0.918 on sequence 004 (Figs.~\ref{fig:3} and \ref{fig:4}). Under severe overexposure, RGB texture and edges weaken, and the compared trackers exhibit varying localization drift. Our method achieves 0.944 and 0.909 on the two sequences at frame 60, while RDTTrack scores 0.150 on sequence 004. After exposure recovers at frame 85, our method maintains IoU above 0.94 in both sequences.

\FloatBarrier
\subsection{Degradation and Recovery Behavior}

\begin{figure}[!htbp]
\centering
\includegraphics[width=\linewidth,keepaspectratio]{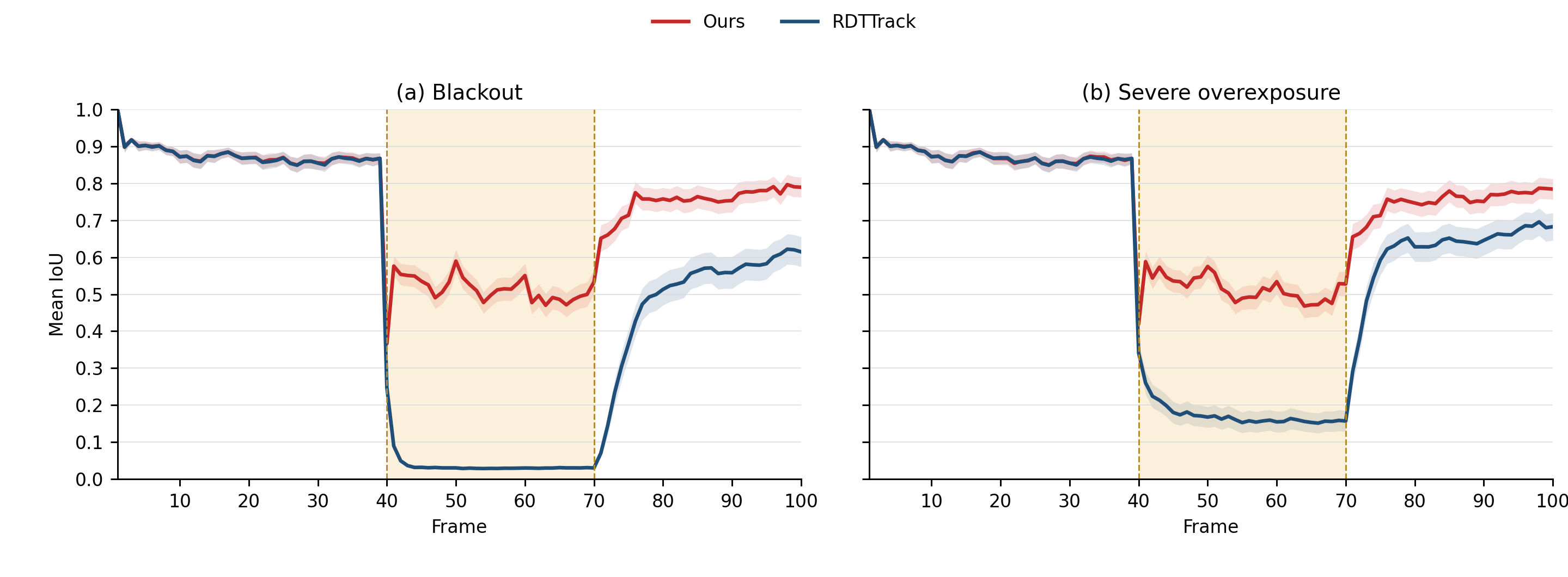}
\caption{Tracking performance during severe exposure degradation and recovery. (a) Blackout. (b) Severe overexposure with RGB gain 8. Curves show the unsmoothed frame-wise mean IoU across sequences 001--100. Shaded bands indicate the standard error across sequences ($\mathrm{SD}/\sqrt{100}$). The shaded background marks the degradation window at frames 40--70.}\label{fig:5}
\end{figure}

Figure~\ref{fig:5} shows frame-wise mean IoU across all 100 controlled sequences for our method and RDTTrack. Under blackout and severe overexposure, event-window IoU is 0.512 and 0.514 for our method, compared with 0.039 and 0.176 for RDTTrack. Recovery-window IoU reaches 0.753 and 0.751, compared with 0.500 and 0.620 for RDTTrack. The gains emerge during degradation and persist after exposure recovers.

Combined degradation reveals how auxiliary-input quality affects takeover. With overexposure and thermal degradation, our method achieves event-window IoU of 0.500, compared with 0.478 for RDTTrack. Adding depth holes reduces IoU to 0.453 under S6, below RDTTrack's 0.467. This result identifies joint auxiliary degradation as a condition in which takeover loses its advantage.

\clearpage
\subsection{Overall Comparison on Natural Datasets}

The same-backbone comparison shows a positive effect on DepthTrack: overall F-score increases from 0.5180 to 0.5312, with a paired 95\% confidence interval above zero. Tables~\ref{tab:4}--\ref{tab:6} report the overall results on the three natural datasets.

\begin{table}[H]
\centering
\scriptsize
\setlength{\tabcolsep}{3pt}
\begin{tabular}{@{}lrrrr@{}}
\toprule
\textbf{Method} & \textbf{Sequences} & \textbf{Success AUC} & \textbf{P@20} & \textbf{Mean IoU} \\
\midrule
Adapted method & 234 & 0.5457 & 0.7445 & 0.5472 \\
Same-backbone baseline & 234 & 0.5439 & 0.7409 & 0.5453 \\
\bottomrule
\end{tabular}
\caption{Overall tracking performance on RGBT234}\label{tab:4}
\end{table}

\begin{table}[H]
\centering
\scriptsize
\setlength{\tabcolsep}{3pt}
\begin{tabular}{@{}lrrrr@{}}
\toprule
\textbf{Method} & \textbf{Sequences} & \textbf{Success AUC} & \textbf{P@20} & \textbf{Mean IoU} \\
\midrule
Adapted method & 245 & 0.3875 & 0.5087 & 0.3879 \\
Same-backbone baseline & 245 & 0.3848 & 0.5053 & 0.3852 \\
\bottomrule
\end{tabular}
\caption{Overall tracking performance on the LasHeR test set}\label{tab:5}
\end{table}

\begin{table}[H]
\centering
\scriptsize
\setlength{\tabcolsep}{3pt}
\begin{tabular}{@{}lrrrr@{}}
\toprule
\textbf{Method} & \textbf{Sequences} & \textbf{F-score} & \textbf{P@20} & \textbf{Mean IoU} \\
\midrule
Adapted method & 50 & 0.5312 & 0.6116 & 0.5195 \\
Same-backbone baseline & 50 & 0.5180 & 0.5979 & 0.5081 \\
\bottomrule
\end{tabular}
\caption{Overall tracking performance on the DepthTrack test set}\label{tab:6}
\end{table}

\begin{figure}[H]
\centering
\includegraphics[width=\linewidth,keepaspectratio]{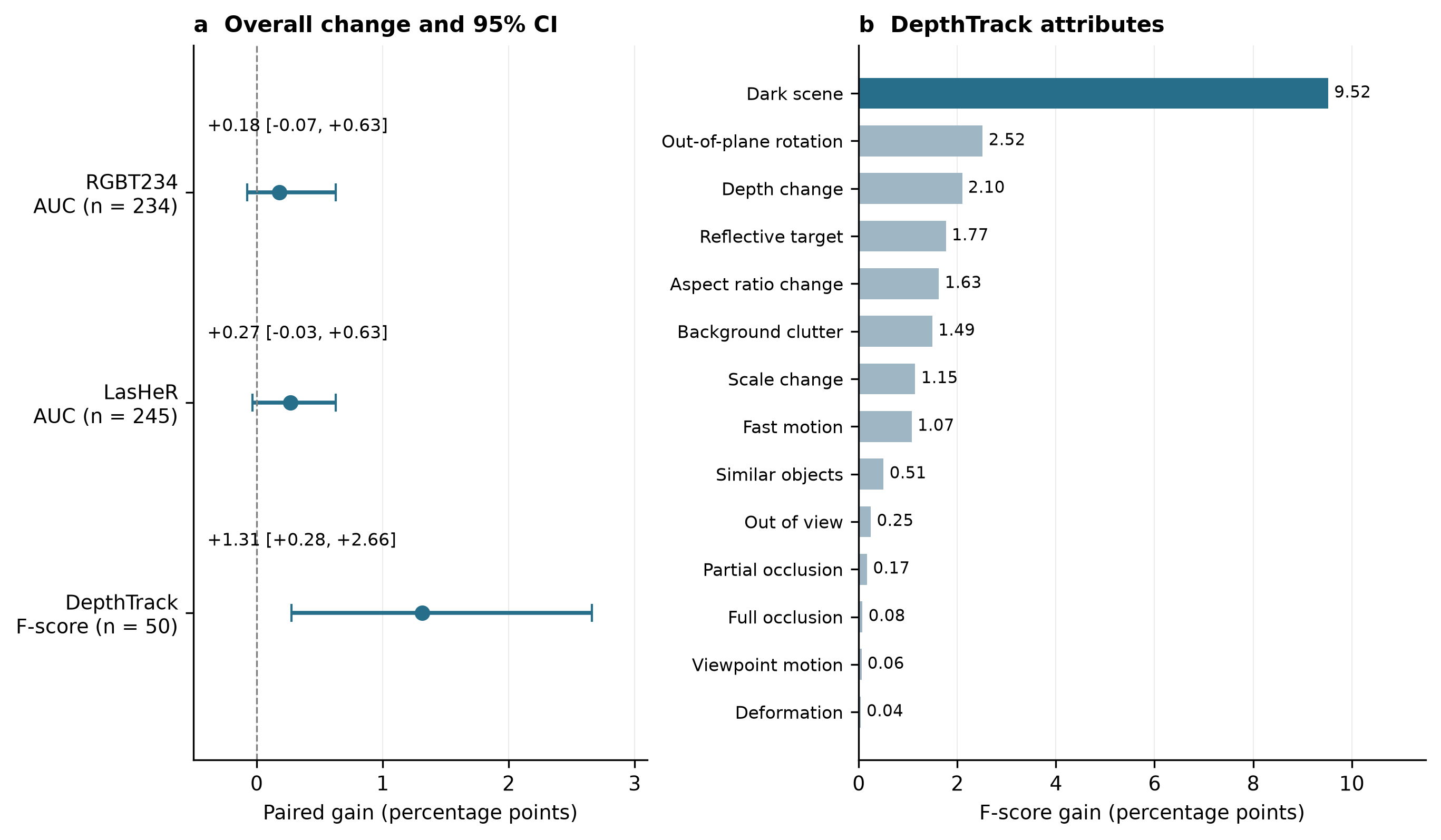}
\caption{Takeover gains on natural datasets. (a) Overall gains over the same-backbone baseline with paired 95\% bootstrap intervals from 10{,}000 sequence-level resamples. RGB-T datasets use AUC, and DepthTrack uses overall F-score. (b) F-score gains for all 14 DepthTrack attributes. Attributes can overlap; the dark-scene attribute includes four sequences. Bars show descriptive point estimates. Horizontal-axis values are expressed in percentage points.}\label{fig:6}
\end{figure}

Unrounded DepthTrack results give an absolute F-score gain of 0.0131 and a relative improvement of approximately 2.54\%; mean IoU and P@20 also increase. RGBT234 and LasHeR show smaller observed AUC increases, from 0.5439 to 0.5457 and from 0.3848 to 0.3875, respectively. Figure~\ref{fig:6} and Table~\ref{tab:7} report paired sequence-level gains and intervals.

\begin{table}[H]
\centering
\scriptsize
\setlength{\tabcolsep}{3pt}
\begin{tabular}{@{}lrrrr@{}}
\toprule
\textbf{Dataset} & \textbf{Metric} & \textbf{Mean gain} & \textbf{95\% interval} & \textbf{Win/Tie/Loss} \\
\midrule
RGBT234 & AUC & +0.0018 & [-0.0007, +0.0063] & 10/212/12 \\
RGBT234 & P@20 & +0.0036 & [-0.0013, +0.0118] & 5/222/7 \\
LasHeR & AUC & +0.0027 & [-0.0003, +0.0063] & 39/166/40 \\
LasHeR & P@20 & +0.0034 & [-0.0004, +0.0080] & 30/181/34 \\
DepthTrack & Mean IoU & +0.0115 & [+0.0026, +0.0225] & 15/30/5 \\
DepthTrack & P@20 & +0.0137 & [+0.0030, +0.0270] & 11/36/3 \\
DepthTrack & F-score & +0.0131 & [+0.0028, +0.0266] & -- \\
\bottomrule
\end{tabular}
\caption{Paired metric gains over the same-backbone baseline on natural datasets}\label{tab:7}
\end{table}

On DepthTrack, the paired 95\% intervals for mean IoU and P@20 also lie entirely above zero. Mean IoU improves on 15 sequences, is unchanged on 30, and decreases on 5. The paired intervals on RGBT234 and LasHeR span zero; AUC is unchanged on 212 and 166 sequences, respectively.

\FloatBarrier
\subsection{Challenging Attributes and Takeover Behavior}

We examine attribute-wise performance and sequence-wise takeover effects by comparing the adapted method with its same-backbone baseline under identical input modalities and pretrained weights.

\begin{table}[!htbp]
\centering
\scriptsize
\setlength{\tabcolsep}{3pt}
\resizebox{\linewidth}{!}{%
\begin{tabular}{@{}lrrrr@{}}
\toprule
\textbf{Attribute} & \textbf{Sequences} & \textbf{Ours} & \textbf{Baseline} & \textbf{Gain} \\
\midrule
Dark scene & 4 & 0.4701 & 0.3749 & +0.0952 \\
Out-of-plane rotation & 43 & 0.5451 & 0.5199 & +0.0252 \\
Depth change & 44 & 0.4389 & 0.4179 & +0.0210 \\
Reflective target & 7 & 0.5109 & 0.4932 & +0.0177 \\
Aspect-ratio change & 48 & 0.4650 & 0.4487 & +0.0163 \\
Background clutter & 29 & 0.4513 & 0.4364 & +0.0149 \\
Scale change & 49 & 0.4714 & 0.4599 & +0.0115 \\
Fast motion & 50 & 0.3915 & 0.3808 & +0.0107 \\
Similar object & 21 & 0.4839 & 0.4789 & +0.0051 \\
Out of view & 36 & 0.3538 & 0.3513 & +0.0025 \\
Partial occlusion & 40 & 0.3367 & 0.3350 & +0.0017 \\
Full occlusion & 7 & 0.0063 & 0.0055 & +0.0008 \\
Viewpoint motion & 6 & 0.7522 & 0.7517 & +0.0006 \\
Deformation & 15 & 0.7195 & 0.7191 & +0.0004 \\
\bottomrule
\end{tabular}
}
\caption{Tracking F-score by attribute on DepthTrack}\label{tab:8}
\end{table}

On the dark-scene attribute of DepthTrack, F-score increases from 0.3749 to 0.4701, a gain of 9.52 percentage points (Table~\ref{tab:8}). The attribute covers four sequences and 2435 labeled frames.

F-score point estimates improve over the same-backbone baseline on all 14 evaluated attributes. Gains reach 0.0252 for out-of-plane rotation, 0.0210 for depth change, and 0.0177 for reflective targets. Figure~\ref{fig:6} shows the largest attribute gain in dark scenes, with smaller gains across the remaining conditions.

\begin{table}[!htbp]
\centering
\scriptsize
\setlength{\tabcolsep}{3pt}
\resizebox{\linewidth}{!}{%
\begin{tabular}{@{}lrrrrr@{}}
\toprule
\textbf{Dataset} & \textbf{Takeover sequences} & \textbf{Takeover-frame proportion} & \textbf{Group metric} & \textbf{Mean group gain} & \textbf{Win/Loss} \\
\midrule
RGBT234 & 10/234 & 0.79\% & AUC & +0.0364 & 4/6 \\
LasHeR & 33/245 & 3.02\% & AUC & +0.0121 & 19/14 \\
DepthTrack & 5/50 & 1.14\% & Mean IoU & +0.0985 & 5/0 \\
\bottomrule
\end{tabular}
}
\caption{High-intensity takeover and mean gains within takeover groups}\label{tab:9}
\end{table}

High-intensity takeover ($s\geq0.5$) occurs in 0.79\% of frames on RGBT234, 3.02\% on LasHeR, and 1.14\% on DepthTrack (Table~\ref{tab:9}). These proportions use all frames after initialization and show that strong intervention is sparse on natural sequences. Frames with $0<s<0.5$ use weaker content mixing.

All five DepthTrack sequences with high-intensity takeover show gains, with a mean IoU increase of 0.0985. Excluding the two sequences with the largest gains leaves a mean increase of 0.0669 across the remaining three. Within the RGBT234 and LasHeR takeover groups, mean AUC gains are 0.0364 and 0.0121, with win/loss counts of 4/6 and 19/14, respectively. The group results show that takeover effects vary across modalities and scenes.

\begin{table}[!htbp]
\centering
\scriptsize
\setlength{\tabcolsep}{3pt}
\resizebox{\linewidth}{!}{%
\begin{tabular}{@{}llrrr@{}}
\toprule
\textbf{Dataset} & \textbf{Sequence} & \textbf{Ours} & \textbf{Baseline} & \textbf{Difference} \\
\midrule
RGBT234 & kite2 & 0.5295 & 0.1097 & +0.4198 \\
RGBT234 & kettle & 0.3235 & 0.2303 & +0.0932 \\
RGBT234 & kite4 & 0.5498 & 0.5915 & -0.0417 \\
RGBT234 & man45 & 0.1841 & 0.2333 & -0.0492 \\
LasHeR & rightblkfatboyleftwhite & 0.3764 & 0.1085 & +0.2679 \\
LasHeR & rightdarksingleman & 0.2123 & 0.0044 & +0.2079 \\
LasHeR & minibusgoes2left & 0.2115 & 0.3046 & -0.0931 \\
LasHeR & boyaroundtrees & 0.0551 & 0.1513 & -0.0962 \\
DepthTrack & roller\_indoor & 0.4277 & 0.2809 & +0.1468 \\
DepthTrack & pot\_indoor & 0.5426 & 0.3976 & +0.1450 \\
DepthTrack & bag02\_indoor & 0.3618 & 0.3647 & -0.0029 \\
DepthTrack & bottle04\_indoor & 0.3736 & 0.3970 & -0.0234 \\
\bottomrule
\end{tabular}
}
\caption{Sequences with the largest metric gains and declines}\label{tab:10}
\end{table}

Table~\ref{tab:10} identifies the sequences with the largest gains and declines on each dataset. Large gains occur on \texttt{kite2}, \texttt{rightdarksingleman}, and \texttt{roller\_indoor}, while performance decreases on \texttt{kite4} and \texttt{boyaroundtrees}. These cases illustrate how takeover changes tracking performance across individual scenes.

\FloatBarrier
\clearpage
\subsection{Ablation Study}

To assess the roles of temporal switching constraints and response-guided auxiliary allocation, we compare the full method with two ablated variants on RGBDT500 sequences 001--100. Each sequence uses its first 100 frames, with degradation applied at frames 40--70. The first variant disables the temporal state machine and directly uses the frame-wise takeover strength. The second fixes the depth share at $\beta=0.5$. All other settings remain unchanged. Table~\ref{tab:11} reports mean event-window IoU under moderate darkening, blackout, moderate overexposure, and severe overexposure.

\begin{table}[H]
\centering
\scriptsize
\setlength{\tabcolsep}{4pt}
\begin{tabular}{@{}lrrr@{}}
\toprule
\textbf{Condition} & \textbf{Full method} & \textbf{Without temporal constraints} & \textbf{Fixed allocation} \\
\midrule
Moderate darkening & \textbf{0.6668} & 0.6530 & 0.6548 \\
Blackout & \textbf{0.5116} & 0.4351 & 0.4645 \\
Moderate overexposure & \textbf{0.5605} & 0.5557 & 0.5231 \\
Severe overexposure & \textbf{0.5143} & 0.4476 & 0.4676 \\
\midrule
Mean & \textbf{0.5633} & 0.5229 & 0.5275 \\
\bottomrule
\end{tabular}
\caption{Module ablation under controlled RGB degradation. Bold values denote the highest score in each row.}\label{tab:11}
\end{table}

The full method achieves the highest event-window IoU in all four conditions. Removing temporal switching constraints reduces the four-condition mean from 0.5633 to 0.5229. The decreases under blackout and severe overexposure are 0.0765 and 0.0667, respectively, larger than those under moderate degradation. This indicates that temporal constraints contribute most during severe exposure failures by sustaining effective content takeover.

Fixing the auxiliary allocation at $\beta=0.5$ reduces the four-condition mean to 0.5275. Relative to the full method, event-window IoU decreases by 0.0472 under blackout, 0.0374 under moderate overexposure, and 0.0467 under severe overexposure. These results indicate that response-guided depth--thermal allocation is more effective than an equal fixed allocation in these conditions. The two components regulate takeover persistence and auxiliary content selection, respectively.

\FloatBarrier
\subsection{Parameter Sensitivity}

Under blackout, we examine the entry threshold $\theta_{\mathrm{on}}$, exit threshold $\theta_{\mathrm{off}}$, and dwell period $N$. Starting from $\theta_{\mathrm{on}}=0.5$, $\theta_{\mathrm{off}}=0.2$, and $N=5$, each test changes only one parameter while keeping the others fixed. Table~\ref{tab:12} reports event-window IoU for frames 40--70, recovery-window IoU for frames 71--100, and full-sequence AUC over the first 100 frames. These parameters govern state transitions; frame-wise takeover strength and auxiliary allocation remain input- and response-dependent.

\begin{table}[H]
\centering
\scriptsize
\setlength{\tabcolsep}{6pt}
\begin{tabular}{@{}lrrrr@{}}
\toprule
\textbf{Parameter} & \textbf{Value} & \textbf{Event IoU} & \textbf{Recovery IoU} & \textbf{AUC} \\
\midrule
$\theta_{\mathrm{on}}$ & 0.4 & 0.5117 & 0.7614 & 0.7162 \\
 & \textbf{0.5} & 0.5116 & 0.7534 & 0.7145 \\
 & 0.6 & 0.5122 & 0.7464 & 0.7121 \\
\midrule
$\theta_{\mathrm{off}}$ & 0.1 & 0.5167 & 0.7735 & 0.7213 \\
 & \textbf{0.2} & 0.5116 & 0.7534 & 0.7145 \\
 & 0.3 & 0.5123 & 0.7637 & 0.7171 \\
\midrule
$N$ & 3 & 0.5088 & 0.7551 & 0.7134 \\
 & \textbf{5} & 0.5116 & 0.7534 & 0.7145 \\
 & 7 & 0.5165 & 0.7653 & 0.7189 \\
\bottomrule
\end{tabular}
\caption{Parameter sensitivity under RGB blackout. Bold values identify the main setting.}\label{tab:12}
\end{table}

Across the tested settings, event-window IoU ranges from 0.5088 to 0.5167, a maximum difference of 0.0079. For the tested entry thresholds, the difference is less than 0.001. Increasing the dwell period from $N=3$ to $N=7$ raises event-window IoU from 0.5088 to 0.5165. Thus, blackout-period localization varies only modestly across these nearby parameter values.

Recovery-window IoU varies from 0.7464 to 0.7735. Among the tested settings, $\theta_{\mathrm{off}}=0.1$ gives the highest recovery-window IoU and AUC, at 0.7735 and 0.7213, respectively. Increasing the dwell period from $N=5$ to $N=7$ raises recovery-window IoU from 0.7534 to 0.7653 and AUC from 0.7145 to 0.7189. Event-window localization varies little across the tested switching settings. Recovery-window IoU shows greater variation.

\FloatBarrier
\section{Conclusion}

Response-guided content takeover sustains tracking through abrupt RGB failure by shifting template and search content toward informative auxiliary observations. Temporal gating regulates the strength and persistence of this shift in a frozen tracker.

Across 100 controlled RGBDT500 sequences, event-window IoU reaches 0.512 under blackout and 0.514 under severe overexposure, exceeding the highest baseline scores by 0.110 and 0.091, respectively. Higher recovery-window IoU shows that the gains persist after exposure recovers. On DepthTrack, overall F-score increases from 0.5180 to 0.5312 relative to the same-backbone baseline, with a paired 95\% confidence interval above zero. Joint degradation of the auxiliary inputs reduces the benefit under S6. The controlled and DepthTrack results establish dynamic content takeover as an effective way to sustain matching during severe RGB exposure degradation.

\clearpage
\section*{CRediT authorship contribution statement}

\textbf{Yanze Wang:} Conceptualization, Methodology, Software, Validation, Formal analysis, Investigation, Writing -- original draft, Visualization.
\textbf{Jinxu Huo:} Data curation, Formal analysis.
\textbf{Jie Li:} Data curation, Investigation.
\textbf{Mandong Hu:} Conceptualization, Supervision, Project administration, Writing -- review \& editing.

\section*{Declaration of competing interest}

The authors declare that they have no known competing financial interests or personal relationships that could have appeared to influence the work reported in this paper.

\section*{Funding}

This research did not receive any specific grant from funding agencies in the public, commercial, or not-for-profit sectors.

\section*{Data availability}

All datasets and pretrained weights used in this study are publicly available and were released by their original authors. RGBDT500, together with its RDTTrack baseline and weights, is available at \url{https://github.com/xuefeng-zhu5/RGBDT500}. DepthTrack~\cite{ref9}, LasHeR~\cite{ref10}, and RGBT234~\cite{ref11} are distributed by their original authors, and the OSTrack~\cite{ref14}, ViPT~\cite{ref18}, and SDSTrack~\cite{ref19} weights are those released with the corresponding papers. No new dataset was collected. The controlled degradation variants are generated deterministically from RGBDT500 using the operations described in Section~4.1. Our code is publicly available at \url{https://github.com/wangyanze123456/rdtnew}.

\section*{Declaration of generative AI and AI-assisted technologies in the manuscript preparation process}

During the preparation of this work the author(s) used ChatGPT in order to improve the language and clarity of the manuscript. After using this tool/service, the author(s) reviewed and edited the content as needed and take(s) full responsibility for the content of the published article.


\clearpage
\begin{thebibliography}{99}
\bibitem{ref1} L. Bertinetto, J. Valmadre, J. F. Henriques, A. Vedaldi, P. H. S. Torr, Fully-Convolutional Siamese Networks for Object Tracking, in: Computer Vision -- ECCV 2016 Workshops, Lecture Notes in Computer Science, vol. 9914, Springer, 2016, pp. 850--865. DOI: 10.1007/978-3-319-48881-3\_56.
\bibitem{ref2} B. Li, J. Yan, W. Wu, Z. Zhu, X. Hu, High Performance Visual Tracking with Siamese Region Proposal Network, in: Proc. IEEE/CVF Conf. Comput. Vis. Pattern Recognit. (CVPR), 2018, pp. 8971--8980. DOI: 10.1109/cvpr.2018.00935.
\bibitem{ref3} M. Danelljan, G. Bhat, F. S. Khan, M. Felsberg, ATOM: Accurate Tracking by Overlap Maximization, in: Proc. IEEE/CVF Conf. Comput. Vis. Pattern Recognit. (CVPR), 2019, pp. 4655--4664. DOI: 10.1109/cvpr.2019.00479.
\bibitem{ref4} G. Bhat, M. Danelljan, L. Van Gool, R. Timofte, Learning Discriminative Model Prediction for Tracking, in: Proc. IEEE/CVF Int. Conf. Comput. Vis. (ICCV), 2019, pp. 6181--6190. DOI: 10.1109/iccv.2019.00628.
\bibitem{ref5} M. Danelljan, L. Van Gool, R. Timofte, Probabilistic Regression for Visual Tracking, in: Proc. IEEE/CVF Conf. Comput. Vis. Pattern Recognit. (CVPR), 2020, pp. 7181--7190. DOI: 10.1109/cvpr42600.2020.00721.
\bibitem{ref6} B. Yan, H. Peng, J. Fu, D. Wang, H. Lu, Learning Spatio-Temporal Transformer for Visual Tracking, in: Proc. IEEE/CVF Int. Conf. Comput. Vis. (ICCV), 2021, pp. 10428--10437. DOI: 10.1109/iccv48922.2021.01028.
\bibitem{ref7} Y. Cui, C. Jiang, L. Wang, G. Wu, MixFormer: End-to-End Tracking with Iterative Mixed Attention, in: Proc. IEEE/CVF Conf. Comput. Vis. Pattern Recognit. (CVPR), 2022, pp. 13598--13608. DOI: 10.1109/cvpr52688.2022.01324.
\bibitem{ref8} X. Chen, H. Peng, D. Wang, H. Lu, H. Hu, SeqTrack: Sequence to Sequence Learning for Visual Object Tracking, in: Proc. IEEE/CVF Conf. Comput. Vis. Pattern Recognit. (CVPR), 2023, pp. 14572--14581. DOI: 10.1109/cvpr52729.2023.01400.
\bibitem{ref9} S. Yan, J. Yang, J. K\"apyl\"a, F. Zheng, A. Leonardis, J.-K. K\"am\"ar\"ainen, DepthTrack: Unveiling the Power of RGBD Tracking, in: Proc. IEEE/CVF Int. Conf. Comput. Vis. (ICCV), 2021, pp. 10705--10713. DOI: 10.1109/iccv48922.2021.01055.
\bibitem{ref10} C. Li, W. Xue, Y. Jia, Z. Qu, B. Luo, J. Tang, D. Sun, LasHeR: A Large-Scale High-Diversity Benchmark for RGBT Tracking, IEEE Trans. Image Process. 31 (2022) 392--404. DOI: 10.1109/tip.2021.3130533.
\bibitem{ref11} C. Li, X. Liang, Y. Lu, N. Zhao, J. Tang, RGB-T object tracking: Benchmark and baseline, Pattern Recognit. 96 (2019) 106977. DOI: 10.1016/j.patcog.2019.106977.
\bibitem{ref12} T. Baltru\v{s}aitis, C. Ahuja, L.-P. Morency, Multimodal Machine Learning: A Survey and Taxonomy, IEEE Trans. Pattern Anal. Mach. Intell. 41(2) (2019) 423--443. DOI: 10.1109/tpami.2018.2798607.
\bibitem{ref13} X.-F. Zhu, T. Xu, Y. Pan, J. Gu, X. Li, J. Lu, X.-J. Wu, J. Kittler, Collaborating Vision, Depth, and Thermal Signals for Multi-Modal Tracking: Dataset and Algorithm, Adv. Neural Inf. Process. Syst. 38 (2025) 138217--138238. DOI: 10.52202/085713-4156.
\bibitem{ref14} B. Ye, H. Chang, B. Ma, S. Shan, X. Chen, Joint Feature Learning and Relation Modeling for Tracking: A One-Stream Framework, in: Computer Vision -- ECCV 2022, Lecture Notes in Computer Science, vol. 13682, Springer, 2022, pp. 341--357. DOI: 10.1007/978-3-031-20047-2\_20.
\bibitem{ref15} M. Jia, L. Tang, B.-C. Chen, C. Cardie, S. Belongie, B. Hariharan, S.-N. Lim, Visual Prompt Tuning, in: Computer Vision -- ECCV 2022, Lecture Notes in Computer Science, vol. 13693, Springer, 2022, pp. 709--727. DOI: 10.1007/978-3-031-19827-4\_41.
\bibitem{ref16} E. J. Hu, Y. Shen, P. Wallis, Z. Allen-Zhu, Y. Li, S. Wang, L. Wang, W. Chen, LoRA: Low-Rank Adaptation of Large Language Models, in: International Conference on Learning Representations (ICLR), 2022. https://openreview.net/forum?id=nZeVKeeFYf9.
\bibitem{ref17} X. Wang, X. Shu, S. Zhang, B. Jiang, Y. Wang, Y. Tian, F. Wu, MFGNet: Dynamic Modality-Aware Filter Generation for RGB-T Tracking, IEEE Trans. Multimedia 25 (2023) 4335--4348. DOI: 10.1109/TMM.2022.3174341.
\bibitem{ref18} J. Zhu, S. Lai, X. Chen, D. Wang, H. Lu, Visual Prompt Multi-Modal Tracking, in: Proc. IEEE/CVF Conf. Comput. Vis. Pattern Recognit. (CVPR), 2023, pp. 9516--9526. DOI: 10.1109/CVPR52729.2023.00918.
\bibitem{ref19} X. Hou, J. Xing, Y. Qian, Y. Guo, S. Xin, J. Chen, K. Tang, M. Wang, Z. Jiang, L. Liu, Y. Liu, SDSTrack: Self-Distillation Symmetric Adapter Learning for Multi-Modal Visual Object Tracking, in: Proc. IEEE/CVF Conf. Comput. Vis. Pattern Recognit. (CVPR), 2024, pp. 26541--26551. DOI: 10.1109/CVPR52733.2024.02507.
\bibitem{ref20} M. Guo, W. Tan, W. Ran, L. Jing, Z. Zhang, DreamTrack: Dreaming the Future for Multimodal Visual Object Tracking, in: Proc. IEEE/CVF Conf. Comput. Vis. Pattern Recognit. (CVPR), 2025, pp. 7201--7210. DOI: 10.1109/CVPR52734.2025.00675.
\bibitem{ref21} X. Liu, H. Li, V. Sheng, Y. Ma, X. Liang, G. Wang, Scale-Aware Attention and Multi-Modal Prompt Learning With Fusion Adapter for RGBT Tracking, IEEE Trans. Multimedia 28 (2026) 344--359. DOI: 10.1109/TMM.2025.3623526.
\bibitem{ref22} X. Lan, M. Ye, R. Shao, B. Zhong, D. K. Jain, H. Zhou, Online Non-Negative Multi-Modality Feature Template Learning for RGB-Assisted Infrared Tracking, IEEE Access 7 (2019) 67761--67771. DOI: 10.1109/ACCESS.2019.2916895.
\bibitem{ref23} M. Zhou, X. Zhao, F. Luo, J. Luo, H. Pu, T. Xiang, Robust RGB-T Tracking via Adaptive Modality Weight Correlation Filters and Cross-modality Learning, ACM Trans. Multimedia Comput. Commun. Appl. 20(4) (2024) Article 95, 1--20. DOI: 10.1145/3630100.
\bibitem{ref24} X. Zhu, J. Liu, X. Xiong, Z. Luo, Maximize Peak-to-Sidelobe Ratio for Real-Time RGB-T Tracking, IEEE Trans. Instrum. Meas. 73 (2024) 1--4. DOI: 10.1109/TIM.2024.3351246.
\bibitem{ref25} F. Zhang, S. Ma, Correlation Filter RGB-T Tracker with Modality and Channel Reliability, in: The International Conference on Image, Vision and Intelligent Systems (ICIVIS 2021), Lecture Notes in Electrical Engineering, vol. 813, Springer, 2022, pp. 691--701. DOI: 10.1007/978-981-16-6963-7\_61.
\bibitem{ref26} A. Luke\v{z}i\v{c}, T. Voj\'{\i}\v{r}, L. \v{C}ehovin Zajc, J. Matas, M. Kristan, Discriminative Correlation Filter Tracker with Channel and Spatial Reliability, Int. J. Comput. Vis. 126(7) (2018) 671--688. DOI: 10.1007/s11263-017-1061-3.
\bibitem{ref27} J. Liu, W. Ke, H. Sheng, Robust RGB-T Tracking via Multi-Feature Response Adaptive Fusion and Dynamic Selection Recovery, IEEE Trans. Circuits Syst. Video Technol. 36(1) (2026) 5--21. DOI: 10.1109/tcsvt.2025.3595519.
\bibitem{ref28} H. Ma, S. T. Acton, Z. Lin, SITUP: Scale Invariant Tracking Using Average Peak-to-Correlation Energy, IEEE Trans. Image Process. 29 (2020) 3546--3557. DOI: 10.1109/tip.2019.2962694.
\bibitem{ref29} Y. Xu, Z. Wang, Z. Li, Y. Yuan, G. Yu, SiamFC++: Towards Robust and Accurate Visual Tracking with Target Estimation Guidelines, Proc. AAAI Conf. Artif. Intell. 34(7) (2020) 12549--12556. DOI: 10.1609/aaai.v34i07.6944.
\bibitem{ref30} X. Hu, J. Li, Y. Yang, F. Wang, Reliability verification-based convolutional neural networks for object tracking, IET Image Process. 13(1) (2019) 175--185. DOI: 10.1049/iet-ipr.2018.5785.
\bibitem{ref31} S. Chen, C. Qiu, Z. Zhang, An efficient method for tracking failure detection using parallel correlation filtering and Siamese network, Appl. Intell. 52(7) (2022) 7713--7722. DOI: 10.1007/s10489-021-02768-7.
\bibitem{ref32} J. Liu, P. Ye, X. Zhang, G. Xiao, Real-time long-term tracking with reliability assessment and object recovery, IET Image Process. 15(4) (2021) 918--935. DOI: 10.1049/ipr2.12072.
\bibitem{ref33} C. Chen, Q. Chen, J. Xu, V. Koltun, Learning to See in the Dark, in: Proc. IEEE/CVF Conf. Comput. Vis. Pattern Recognit. (CVPR), 2018, pp. 3291--3300. DOI: 10.1109/cvpr.2018.00347.
\bibitem{ref34} C. Guo, C. Li, J. Guo, C. C. Loy, J. Hou, S. Kwong, R. Cong, Zero-Reference Deep Curve Estimation for Low-Light Image Enhancement, in: Proc. IEEE/CVF Conf. Comput. Vis. Pattern Recognit. (CVPR), 2020, pp. 1777--1786. DOI: 10.1109/cvpr42600.2020.00185.
\bibitem{ref35} G. S. Deaecto, M. Souza, J. C. Geromel, Chattering free control of continuous-time switched linear systems, IET Control Theory Appl. 8(5) (2014) 348--354. DOI: 10.1049/iet-cta.2013.0065.
\bibitem{ref36} Y. Wang, J. Lu, Y. Lou, Stability of switched systems with limiting average dwell time, Int. J. Robust Nonlinear Control 29(16) (2019) 5520--5532. DOI: 10.1002/rnc.4682.
\bibitem{ref37} C. Albea-Sanchez, O. L\'{o}pez-Santos, D. A. Zambrano-Prada, F. Gordillo, G. Garcia, On the Practical Stability of Hybrid Control Algorithm With Minimum Dwell Time for a DC--AC Converter, IEEE Trans. Control Syst. Technol. 27(6) (2019) 2581--2588. DOI: 10.1109/tcst.2018.2870843.
\end{thebibliography}
\end{document}